\RequirePackage[T1]{fontenc}
\documentclass[letterpaper, 10 pt, conference]{ieeeconf}
\IEEEoverridecommandlockouts
\usepackage{tgtermes}
\usepackage{amsmath,amssymb}
\usepackage{graphicx}
\newcommand{\toprule}{\noalign{\hrule height 0.8pt\vskip 2.5pt}}
\newcommand{\midrule}{\noalign{\vskip 2pt\hrule height 0.4pt\vskip 2.5pt}}
\newcommand{\bottomrule}{\noalign{\vskip 2pt\hrule height 0.8pt\vskip 2pt}}
\usepackage{xcolor}
\usepackage{cite}
\usepackage{url}
\usepackage{iftex}
\DeclareSymbolFont{textletters}{T1}{qtm}{m}{n}
\DeclareSymbolFontAlphabet{\mathrm}{textletters}
\DeclareMathAlphabet{\mathbf}{T1}{qtm}{b}{n}
\makeatletter\def\operator@font{\mathgroup\symtextletters}\makeatother
\newcommand{\avgk}{\mathrm{E}_k}
\newcommand{\tenneg}[1]{10\raisebox{0.6ex}{\scriptsize\textminus #1}}
\makeatletter
\newcommand{\pdfgo}[2]{#2}
\newcommand{\pdfweb}[2]{#2}
\newcommand{\pdfat}[2]{}
\ifXeTeX
  \renewcommand{\pdfgo}[2]{#2}
  \renewcommand{\pdfweb}[2]{#2}
    \renewcommand{\pdfat}[2]{\raisebox{#1}[0pt][0pt]{}}
\else\ifPDFTeX\ifnum\pdfoutput>0
  \renewcommand{\pdfgo}[2]{\leavevmode\pdfstartlink attr{/Border[0 0 0]} goto name{#1}\relax#2\pdfendlink}
  \renewcommand{\pdfweb}[2]{\leavevmode\pdfstartlink attr{/Border[0 0 0]} user{/Subtype/Link/A<</S/URI/URI(#1)>>}\relax#2\pdfendlink}
  \renewcommand{\pdfat}[2]{\raisebox{#1}[0pt][0pt]{\pdfdest name{#2} xyz\relax}}
    \input{glyphtounicode}\pdfgentounicode=1
\fi\fi\fi
\let\lk@url\url
\DeclareRobustCommand{\url}[1]{\pdfweb{#1}{\lk@url{#1}}}
\newcommand{\arxiv}[1]{\pdfweb{https://arxiv.org/abs/#1}{arXiv:#1}}

\let\lk@biblabel\@biblabel
\renewcommand{\@biblabel}[1]{\pdfat{9pt}{cite.#1}\lk@biblabel{#1}}
\def\lk@kind#1:#2\@nil{#1}
\def\lk@first#1#2\@nil{#1}
\def\lk@num#1{\ifcsname r@#1\endcsname\expandafter\expandafter\expandafter\lk@first\csname r@#1\endcsname\@nil\else ?\fi}
\let\lk@ref\ref
\protected\def\ref#1{\pdfgo{\lk@kind#1\@nil.\lk@num{#1}}{\lk@ref{#1}}}
\let\lk@graphics\includegraphics
\renewcommand{\includegraphics}[2][]{\begingroup\sbox\z@{\lk@graphics[#1]{#2}}\pdfat{\ht\z@}{fig.\number\numexpr\value{figure}+1\relax}\usebox\z@\endgroup}
\def\fnum@table{\pdfat{10pt}{tab.\thetable}TABLE~\thetable}
\let\lk@tag\tagform@
\def\tagform@#1{\pdfat{26pt}{eq.\theequation}\lk@tag{#1}}
\renewcommand{\eqref}[1]{\textup{\lk@tag{\ref{#1}}}}
\let\lk@seccnt\@seccntformat
\def\@seccntformat#1{\pdfat{10pt}{sec.\csname the#1\endcsname}\lk@seccnt{#1}}
\makeatother

\title{\LARGE \bf DiffTau: Gradients Through Hard-Contact Events via Saltation Matrices for Both Actor and Critic}
\author{Xiaoyong Zhang, Xiyan Liu, and Guoyong Mao*\thanks{This research was supported by the Zhejiang Provincial Natural Science Foundation of China under Grant No.~LD26A020001 and the National Natural Science Foundation of China under Grant No.~12372167.}\thanks{The authors are with the State Key Laboratory of Fluid Power and Mechatronic Systems, the Key Laboratory of Soft Machines and Smart Devices of Zhejiang Province, the Center for X-Mechanics, and the Department of Engineering Mechanics, Zhejiang University, Hangzhou 310027, China.}\thanks{*Corresponding author (\mbox{guoyongmao@zju.edu.cn}).}\\[3pt] {\normalsize\urlstyle{same} Project page: \url{https://difftau.github.io}}}

\makeatletter\newcommand{\asfigure}{\def\@captype{figure}}\makeatother
\IEEEaftertitletext{\vspace{-0.6\baselineskip}\begin{minipage}{\textwidth}\asfigure
  \centering
  \includegraphics[width=\textwidth]{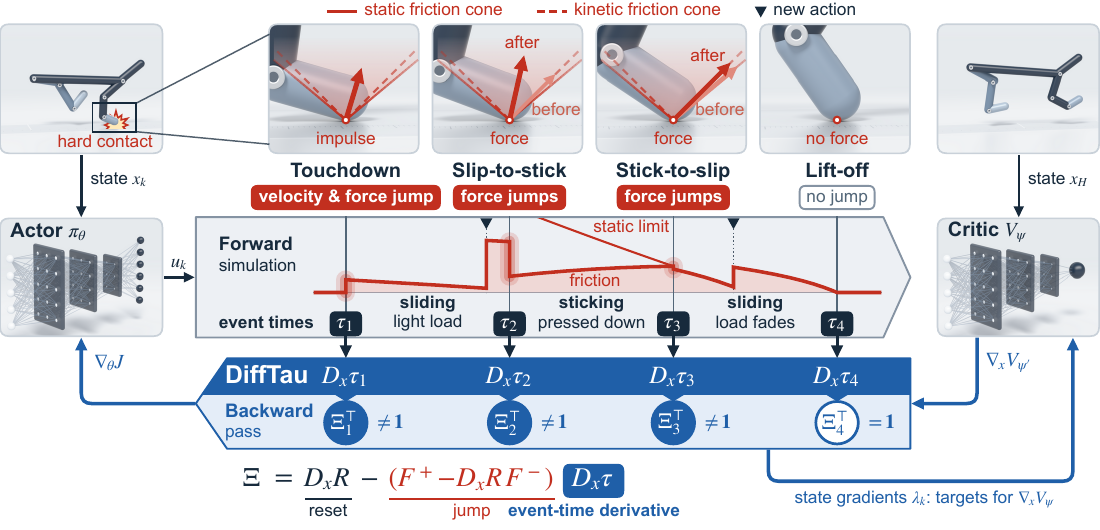}
          \caption{Overview of DiffTau on one footstep of HalfCheetah.
  Top: the robot as the front foot lands and in flight afterwards (illustrative poses), and the impulse or force on the foot at the four contact events, each drawn to its own scale.
  Forward: the simulation locates the event times~$\tau_j$, drawn evenly spaced.
  Backward: the pass starts at the end of the window from the state gradient of the target critic~$V_{\psi'}$.
  At every event, DiffTau applies the transpose of the saltation matrix~$\Xi_j$, in which the derivative $D_x\tau$ multiplies the jump of the dynamics.
  The pass returns both the policy gradient $\nabla_\theta J$ for the actor and the state gradients $\lambda_k$ as targets for the critic.
  Here the static friction coefficient is 1.2 and the kinetic one is 1, whereas training uses equal ones.}
  \label{fig:teaser}
\end{minipage}\vspace{0.4\baselineskip}}
\begin{document}
\maketitle
\thispagestyle{plain}
\pagestyle{plain}

\begin{abstract}
A key challenge for first-order reinforcement learning on legged robots is computing accurate gradients through hard contact.
Each update of the policy, or actor, relies on two gradients, one through a short window of differentiable simulation and one from a critic that estimates the return beyond it.
Neither is reliable.
At touchdown, both velocity and contact force jump, and when sliding starts or stops, friction can jump although velocity is continuous.
Small changes in state or action shift these jumps in time and thus alter all later motion.
Time-stepping simulators hide this shift, so the first gradient misses its effect.
The second is unreliable because a critic fitted only to values can predict the return accurately yet misjudge how it changes with the state.
Fitting the critic to gradients as well helps, but these gradients pass through the same contacts and carry the same error.
We present DiffTau, which computes when every contact event occurs and how this time changes with the state.
The resulting saltation matrices carry gradients across each event, so one backward pass supplies exact gradients for both actor and critic.
On HalfCheetah, the gradients match finite differences to a median relative error below \tenneg{7}.
With event times held fixed, or with only touchdown differentiated, 99\% of them are off by more than 1\%.
After one million samples, DiffTau attains a return of 8114, against 7478 for SAC, 6283 for PPO, and 5504 for SHAC.
It reaches the final return of PPO with 12 times fewer samples and in 35\% of the time of a full PPO run.
Fitting the critic to gradients as well contributes a factor of 4.2 to the saving in samples.
\end{abstract}

\section{Introduction}
\label{sec:intro}

Massively parallel reinforcement learning has become the prevailing approach to legged locomotion~\cite{rudin2021walk,aditya2026bcg}.
Its workhorse, proximal policy optimization (PPO)~\cite{schulman2017ppo}, treats the simulation as a black box and can require some $10^8$ interactions to learn to walk~\cite{rudin2021walk}.
First-order methods such as short-horizon actor-critic (SHAC)~\cite{xu2022shac} and its successors~\cite{georgiev2024ahac,xing2025sapo} instead backpropagate the return through a differentiable simulator, so that each sample gives a direction of improvement and not only a reward.
They do so over a short window and let a learned value function, the critic, estimate the return beyond it.
Each update of the policy, or actor, thus relies on two gradients, one backpropagated through the window and one of the critic with respect to the state at the end of the window.
On legged robots, both can be wrong.

The first gradient is difficult to obtain through ground contact.
Soft contact replaces the rigid ground with a spring, whose stiffness trades gradient quality against physical fidelity.
With a stiff spring, integration errors make the gradient fluctuate~\cite{paulus2026diffmjx},
whereas a soft spring yields policies that degrade under hard contact~\cite{schwarke2025deployable}.

Hard contact avoids this trade-off by treating impacts as instantaneous events, but its gradient then depends on when these events occur.
A foot dropped from slightly higher lands not only faster but also later.
The state thus sets both the effect and the time $\tau$ of this impact, called touchdown, as well as the times of lift-off and of transitions between sticking and sliding.
An event time matters whenever the dynamics jump at that instant.
At touchdown, both the velocity and the contact force jump.
When a foot starts or stops sliding, the velocity is continuous, but the friction force can jump.
If such a jump comes earlier or later, the motion after it changes in proportion to the shift, so an exact gradient must account for it.
Most hard-contact simulators advance in fixed time steps~\cite{stewart1996implicit,acary2008numerical} and detect contact only once per step~\cite{schwarke2025deployable}, which hides how $\tau$ varies with the state.
Even the exact derivative of such a step omits this variation, which can reverse the gradient~\cite{schwarke2025deployable}.

Existing methods mitigate these errors rather than remove them.
Some soften or smooth contact~\cite{xu2022shac,schwarke2025deployable}, truncate rollouts at stiff contacts~\cite{georgiev2024ahac},
or differentiate a learned dynamics model~\cite{liao2026supermimic,amigo2025dmo}.
Others average~\cite{suh2022bundled,aditya2026bcg}, clip~\cite{lu2026nablamimic}, or relax~\cite{kim2026diffcontact,howell2022dojo} the derivatives.
Hybrid systems theory accounts for the missing effect of the event time through the saltation matrix, which maps a perturbation across an event, including the shift of its time.
This matrix has mostly been applied in gait design, trajectory optimization, and state estimation, one trajectory at a time~\cite{kong2024saltation}.
Policy learning instead simulates a batch of environments that all execute the same operations, whereas an exact gradient requires each environment to stop at its own events.
Handling events at common time steps avoids this conflict, but the event time can then only be estimated.
In concurrent work, Smilovich et al.\ take this route and insert saltation matrices into SHAC at contact engagement under soft contact~\cite{smilovich2026mbrl}.

The second gradient has a flaw of its own.
The critic is fitted only to scalar values, which leaves its state gradient unconstrained~\cite{yu2026taming}, so a critic can be accurate in value and still mislead the actor.
Sobolev training adds target derivatives to the fit~\cite{czarnecki2017sobolev}, and recent work obtains them for the critic through known dynamics~\cite{schramm2025sobolev}.
Concurrently, Yu and Ma collect them during the actor's backward pass through a learned world model~\cite{yu2026taming}.
If such targets are computed through hard contact with event times held fixed, which we call \emph{frozen $\tau$}, they carry the same error as the first gradient.
Exact gradients for both the actor and the critic thus require the derivatives of the event times.

We present DiffTau (short for ``differentiable $\tau$''), which treats the time of every contact event as a differentiable function of the state and trains both the actor and the critic with the resulting exact gradients (Fig.~\ref{fig:teaser}).
In the forward pass, all environments attempt the same integration step, and stream compaction gathers the few that encounter an event to solve for its time to within \tenneg{14}\,s.
The implicit function theorem supplies the derivative of each event time, from which automatic differentiation reproduces the saltation matrix of every event type.
The backward pass replays the recorded events in a fixed-length loop shared by all environments and returns the policy gradient for the actor.
The same pass also yields, for every intermediate state, the gradient of the return from that state on, including the effect of the state on later event times.
These gradients become the targets for the state gradient of the critic.

To our knowledge, DiffTau is the first method to train both the actor and the critic with the derivatives of hard-contact event times.
Our contributions are threefold.
\begin{itemize}
  \item \textbf{Exact gradients through hard-contact events.}
        DiffTau differentiates the times of touchdown, lift-off, and stick--slip transitions in every environment of a batch.
        Contact mechanics shows which of these times matter, namely those at which the velocity or the contact force jumps.
        On HalfCheetah, derivatives of the training objective over whole windows match double-precision finite differences to a median relative error below \tenneg{7}.
        With frozen $\tau$, the error exceeds 1\% in 99\% of the windows.
        Differentiating touchdown alone leaves this share at 99\%, whereas adding slip-to-stick transitions lowers it to 4.3\% when static and kinetic friction are equal.
                When static friction is 20\% higher, stick-to-slip transitions matter as well, and omitting them raises the share to 85\%.
    \item \textbf{Exact gradients for both the actor and the critic.}
        One backward pass returns both the policy gradient for the actor and targets for the state gradient of the critic.
        The targets account for every event time and require no extra simulation.
        On HalfCheetah, they make the state gradient of the critic more accurate, reduce the samples needed to reach the final return of PPO from 342{,}000 to 82{,}000, and narrow the 95\% confidence interval of the final return over 16 seeds from [6402, 8025] to [8093, 8118].
  \item \textbf{Better policies from fewer samples.}
        On HalfCheetah, with every method tuned separately, DiffTau attains a higher final return than soft actor-critic (SAC)~\cite{haarnoja2018sac}, PPO, and SHAC with frozen $\tau$.
        It reaches the final return of PPO with 12 times fewer samples and in 35\% of the time of a full PPO run.
        Compared with its variant that differentiates touchdown alone, it attains a higher final return and needs 1.8 times fewer samples to reach that of SAC.
\end{itemize}

\section{Related Work}
\label{sec:related}

\subsection{Locating Contact Events}
Event-driven schemes locate each contact event, whereas time stepping resolves contact over a fixed step~\cite{acary2008numerical,stewart1996implicit}.
Simulators used for robot learning, from MuJoCo~\cite{todorov2012mujoco} to GPU-parallel engines~\cite{makoviychuk2021isaac,freeman2021brax}, use time stepping and register an impact at the step in which it is detected.
Continuous collision detection recovers the instant of a collision~\cite{hu2020difftaichi,zhong2023improving,yang2024jade,dutta2026ellipsoid},
and a linear estimate of this instant brought little benefit to SHAC with hard contact~\cite{schwarke2024learning}.
These methods resolve only the time of a collision, whereas the time of a slip-to-stick transition matters for the gradient as well (Section~\ref{sec:method-grad}).
Finite elements with switch detection locate both contact and stick--slip switches, but for optimal control~\cite{nurkanovic2023fesdj}.
DiffTau locates every contact event with one root finder and differentiates its time for policy learning.

\subsection{Differentiating Contact Events}
Time-stepping simulators differentiate the contact problem of each step~\cite{werling2021nimble,howell2022dojo,kucera2026ostrich} or the whole step~\cite{lu2026nablamimic},
and such gradients suffice to train a one-legged planar robot with SHAC~\cite{lelidec2024highly}.
However, they jump, vanish, or diverge where contacts open and close~\cite{suh2022differentiable,kim2026diffcontact,lu2026nablamimic}.
The exact sensitivity of a time step holds the contact mode fixed and gives no first-order information toward other modes, which is why DiffContact relaxes it~\cite{kim2026diffcontact}.
This sensitivity also lacks a term for the shift of the event time, since an inelastic contact activates at the step in which it is detected.

Hybrid systems theory provides this term through the saltation matrix~\cite{aizerman1958determination,hiskens2000trajectory,saccon2014sensitivity},
which has been used in hybrid state estimation~\cite{kong2021salted,hilqe2025}, trajectory optimization and predictive control~\cite{kong2021ilqr,kong2023hybrid}, and gait design~\cite{tucker2023robust}, as reviewed in~\cite{kong2024saltation}.
These works evaluate its closed form at each transition, whereas DiffTau obtains the same matrix by implicitly differentiating each located event time.
Smilovich et al.\ chain saltation matrices to maximize empowerment~\cite{smilovich2026empowerment} and insert them into SHAC in MuJoCo MJX~\cite{smilovich2026mbrl}.
The latter work corrects only contact engagement under soft contact, whereas DiffTau differentiates touchdown, lift-off, and stick--slip transitions under hard contact.

\subsection{First-Order Learning of Both Actor and Critic}
First-order policy learning has reached legged hardware through a surrogate model~\cite{song2024quadruped}, analytically smoothed contact~\cite{schwarke2025deployable}, or gradients averaged over perturbed contacts~\cite{aditya2026bcg},
and it tracks humanoid motions with a learned world model~\cite{liao2026supermimic} or clipped simulator gradients~\cite{lu2026nablamimic}.
These methods and the learners they build on~\cite{xu2022shac,georgiev2024ahac,xing2025sapo,amigo2025dmo} inherit their contact gradient from a time-stepping simulator or a surrogate of one.

SHAC fits its critic to values alone~\cite{xu2022shac}, although the actor relies on the state gradient of the critic.
Value-gradient learning fits this gradient directly and was reported to be far more efficient than learning the values alone~\cite{fairbank2008value}.
Building on Sobolev training~\cite{czarnecki2017sobolev}, first-order Sobolev reinforcement learning uses differentiable dynamics to supervise the critics of off-policy methods~\cite{schramm2025sobolev}.
Closest to our setting, Yu and Ma align the state gradient of the critic with gradients from the actor's backward pass through a learned world model, for humanoid motion tracking~\cite{yu2026taming}.
Such targets are only as accurate as the derivatives of the dynamics behind them.
DiffTau keeps a SHAC-style learner but takes both the actor's gradient and the critic's targets from one backward pass through hard contact, with every event time differentiated.

\section{Preliminaries}
\label{sec:prelim}

\subsection{Hybrid Dynamics of Legged Contact}
The state $x=(q,v,u,z)$ stacks the generalized coordinates and velocities, the action $u$, and the accumulated reward $z$.
The action is held constant over each control period $\Delta$.
Starting from zero in every control step, $z$ follows $\dot z=r(q,v,u)/\Delta$ and thus ends at the average reward of the step, so every derivative below covers the reward as well.
Each contact point is airborne, sticking, or sliding under Coulomb friction with a kinetic coefficient~$\mu$ and a static coefficient~$\mu_s\ge\mu$.
Together the contact points set the discrete mode $I$, within which the dynamics are smooth:
\begin{equation}
  \dot x = F_I(x), \qquad M(q)\,\dot v = b(q,v,u) + W_I(q)^{\top} f_I ,
  \label{eq:flow}
\end{equation}
where $b$ collects gravity, Coriolis, actuation, and joint-limit forces,
and the forces $f_I=(f_t,f_n)$ along the contact Jacobian $W_I$ hold active points on the ground and sticking points at rest,
with $f_t=-\mu f_n d$ at points sliding in the unit direction~$d$.
Mode $I$ persists while its guards $g(x)$ stay positive:
the gap of an airborne point (touchdown), the normal force of a supported point (lift-off),
the cone margin $\mu_s f_n-|f_t|$ of a sticking point (slip), and the velocity of a sliding point along~$d$ (stick).
An event occurs at the first zero of a guard along the flow $\varphi_I$ of $F_I$:
\begin{equation}
  g\bigl(\varphi_I(\tau, x_0)\bigr) = 0 ,
  \label{eq:tau}
\end{equation}
where $x^-=\varphi_I(\tau,x_0)$ is reset to $x^+=R(x^-)$
and a new mode $I'$ is chosen that satisfies the unilateral and Coulomb conditions.
Touchdown applies a plastic Coulomb impulse $\Lambda$, $v^+ = v^- + M^{-1}W^{\top}\Lambda$ with $q^+=q^-$.
The other events in Table~\ref{tab:events} change only the mode, so $R$ is the identity.
At touchdown, both the velocity and the contact force thus jump, whereas at the other events the state is continuous, and only the contact force, and with it the acceleration, can jump.
By~\eqref{eq:tau}, $\tau$ depends on $x_0$, and hence on the action.

\subsection{Gradients Through an Event}
To first order, a perturbation $\delta x^-$ of the pre-event state shifts the event in~\eqref{eq:tau} by
$\delta\tau = -D_xg\,\delta x^- / (D_xg\,F_I^-)$, with $F_I^-=F_I(x^-)$ and Jacobians taken at the event.
Comparing the nominal and the perturbed trajectories at a common time after the event gives
$\delta x^+ = \Xi\,\delta x^-$ with the saltation matrix~\cite{aizerman1958determination,hiskens2000trajectory,kong2024saltation}
\begin{equation}
  \Xi = D_xR + \frac{\bigl(F_{I'}^+ - D_xR\,F_I^-\bigr)\,D_xg}{D_xg\,F_I^-},
  \label{eq:saltation}
\end{equation}
where $F_{I'}^+=F_{I'}(x^+)$, and the adjoint is pulled back as $\lambda^-=\Xi^{\top}\lambda^+$.
Frozen $\tau$, which holds $\tau$ fixed during differentiation, sets $\delta\tau=0$ and reduces $\Xi$ to $D_xR$.
The omitted second term of~\eqref{eq:saltation} multiplies the jump of the dynamics by the negative derivative of the event time, $-D_x\tau = D_xg/(D_xg\,F_I^-)$.
It has rank at most one, and at touchdown it is nonzero whenever the impulse is,
since the position rows of $F_{I'}^+ - D_xR\,F_I^-$ contain the velocity jump $v^+-v^-$.
A hard-contact time-stepping simulator resolves an impact within a step of fixed size $h$ instead of at $\tau$, which displaces $x^+$ by $O(h)$.
The step does not shift with the state, so its derivative also misses how $\tau$ varies.
Refining the step shrinks the displacement but not this error.
A mass thrown forward that sticks where it lands shows the difference.
Released slightly higher, it flies longer and lands farther ahead, and the derivative of its final position with respect to the release height is the ratio of its horizontal to its vertical speed at impact.
In a time-stepping simulator, it flies for the same number of steps, so this derivative is zero for every step size.

\subsection{First-Order Policy Learning}
At $t_k=k\Delta$, a stochastic policy $\pi_\theta$ samples $u_k$ from an observation of $x_k$ by reparameterization,
and the hybrid flow over one period, started with the action $u_k$ and $z=0$, gives the step map $x_{k+1}=\Phi(x_k,u_k)$, whose component $z_{k+1}$ is the reward $r_k$.
As in SHAC~\cite{xu2022shac}, the actor maximizes over $N$ parallel environments and windows of $H$ steps
\begin{equation}
  J(\theta) = \frac{1}{NH}\sum_{i=1}^{N}\Bigl[\sum_{k=0}^{H-1}\gamma^{k} r_k^{i} + \gamma^{H} V_{\psi'}\bigl(x_H^{i}\bigr)\Bigr],
  \label{eq:shac}
\end{equation}
where $\gamma$ is the discount factor and the target critic $V_{\psi'}$ is a slowly updated copy of a critic $V_\psi$ fitted to temporal-difference (TD($\lambda$)) targets.
Backpropagation through $\Phi$ sees contact only through the step Jacobian
\begin{equation}
  D\Phi = D\varphi_{I_m}\,\Xi_m\,D\varphi_{I_{m-1}} \cdots \Xi_1\,D\varphi_{I_0},
  \label{eq:stepjac}
\end{equation}
with one saltation matrix per event between the flow Jacobians of the visited modes.

\section{Method}
\label{sec:method}

DiffTau evaluates the step map $\Phi$ and its vector--Jacobian product for a batch of environments.
It solves for every event time (Section~\ref{sec:method-fwd}), differentiates it (Section~\ref{sec:method-grad}), and replays the recorded events backward (Section~\ref{sec:method-replay})
to train both a SHAC-style actor (Section~\ref{sec:method-rl}) and its critic (Section~\ref{sec:method-critic}).

\subsection{Solving for Event Times}
\label{sec:method-fwd}

\begin{figure}[t]
\hrule height 0.8pt \vspace{3pt}
\noindent\textbf{Algorithm 1}\; One control step for $N$ environments\par
\vspace{3pt}\hrule\vspace{2pt}
\footnotesize\setlength{\topsep}{0pt}\setlength{\partopsep}{0pt}
\begin{tabbing}
\hspace{1.4em}\=\hspace{1.1em}\=\hspace{1.1em}\=\kill
\textbf{Input:} states $x_i$ with actions $u_i$, modes $I_i$, $i=1,\dots,N$ \\[1pt]
\scriptsize 1 \> $t_i \gets 0$, reselect each mode $I_i$ for the new action \\
\scriptsize 2 \> \textbf{while} some $t_i < \Delta$ \textbf{do} \\
\scriptsize 3 \> \> $h_i \gets \min(h,\,\Delta - t_i)$, \quad $\hat x_i \gets \varphi_{I_i}(h_i, x_i)$ \` {\scriptsize all $i$ in parallel} \\
\scriptsize 4 \> \> $\mathcal{E} \gets \{\, i : \min_\ell g_\ell(\hat x_i) < 0 \,\}$ \\
\scriptsize 5 \> \> \textbf{for} $i \notin \mathcal{E}$: \; $x_i \gets \hat x_i$, \; $t_i \gets t_i + h_i$ \\
\scriptsize 6 \> \> \textbf{for} $i \in \mathcal{E}$, gathered into $C$ slots: \` {\scriptsize stream compaction} \\
\scriptsize 7 \> \> \> $\tau_i \gets$ first root of $\min_\ell g_\ell(\varphi_{I_i}(\cdot, x_i))$ in $(0, h_i]$ \\
\scriptsize 8 \> \> \> $x_i \gets R(\varphi_{I_i}(\tau_i, x_i))$, \; $I_i \gets$ new mode, \; $t_i \gets t_i + \tau_i$ \\
\scriptsize 9 \> \> append branches, $\tau_i$, guard indices, and modes to the tape \\[1pt]
\textbf{Output:} $x_i$, $I_i$, tape
\end{tabbing}
\vspace{2pt}\hrule height 0.8pt
\end{figure}

\subsubsection*{Contact forces}
Integrating a mode and checking its guards both require the contact forces.
Within mode $I$, let $G_I$ stack the rows of $W_I$ along which no motion is allowed,
namely the normal rows of all active points and the tangential rows of the sticking ones.
Differentiating $G_I v = 0$ gives $G_I\dot v + \dot G_I v = 0$.
A sliding point instead carries friction $-\mu f_n d$ along its tangential rows.
Adding $-\mu d^{\top}$ times those rows to the point's normal row turns $G_I$ into $\tilde G_I$, so that $W_I^{\top} f_I = \tilde G_I^{\top}\hat f$
with $\hat f$ the forces along $G_I$.
Substituting~\eqref{eq:flow} then yields
\begin{equation}
  \bigl(G_I M^{-1} \tilde G_I^{\top}\bigr) \hat f = -\bigl(G_I M^{-1} b + \dot G_I v\bigr).
  \label{eq:force}
\end{equation}
The contact force thus follows from the constraint, with neither a penalty stiffness nor penetration.
With friction, \eqref{eq:force} may have no admissible solution at a sliding point, which is known as the Painlev\'e paradox~\cite{champneys2016painleve}.
An impulse then stops the sliding, although no collision occurs.

\subsubsection*{Batched integration with compacted root finding}
A control period $\Delta$ is divided into $K$ substeps of length $h=\Delta/K$, and $\varphi_I$ is one step of the classical fourth-order Runge--Kutta method (RK4).
Algorithm~1 summarizes one control step.
All environments first advance by one trial substep in their current modes.
Environments whose guards are positive at its end accept it.
The others have crossed an event, so they discard the substep and search for the event time.

Only a few environments meet an event in a given substep, yet under batched execution all others would wait for their root search.
We therefore gather the affected environments into a buffer of $C$ slots by stream compaction and search only there.
Each slot repeats the substep with a shorter length $s$ and brackets the first zero of $\min_\ell g_\ell(\varphi_I(s,x))$ by the Illinois variant of regula falsi, safeguarded by bisection.
The search stops once the bracket is shorter than \tenneg{14}\,s.
Because it evaluates the integrator itself rather than an interpolant, the root satisfies the guard of the simulated trajectory.
Environments beyond the buffer capacity keep their state and are served in the next iteration, so $C$ affects speed but not the result.

At the event, the reset $R$ is applied and the new mode is the first combination of contact states, tried in a fixed order starting from sticking, that satisfies the unilateral and Coulomb conditions.
The environment then continues from $\tau$ on its own clock, and all environments meet again at the end of the control step, where the last substep is shortened to fit.
An environment with too many events in one control step is recomputed with a finer $h$ and left out of the actor gradient of that step.

\subsection{Differentiating Event Times}
\label{sec:method-grad}

The root search returns $\tau$ as a number and thereby loses its dependence on the state.
Let $\bar\tau$ be this number, and let a bar denote any value treated as a constant in differentiation.
DiffTau restores the dependence by replacing $\bar\tau$ with
\begin{equation}
  \hat\tau(x) = \bar\tau - \frac{g_\ell\bigl(\varphi_I(\bar\tau, x)\bigr) - \overline{g_\ell\bigl(\varphi_I(\bar\tau, x)\bigr)}}{\overline{\dot g_\ell}},
  \label{eq:implicit}
\end{equation}
where $g_\ell$ is the guard that triggered the event and $\dot g_\ell = \partial g_\ell(\varphi_I(\tau,x))/\partial\tau$ is its rate at $\bar\tau$, which equals $D_xg_\ell\,F_I^-$ along the exact flow.
The fraction is zero in value, so the forward trajectory does not change.
Differentiating~\eqref{eq:implicit}, however, gives $D\hat\tau = -D_xg_\ell\,D\varphi_I / \dot g_\ell$, which is the implicit derivative of~\eqref{eq:tau}.

A control step with one event composes the flow before the event, the reset, and the flow after it,
\begin{equation}
  \Phi(x) = \varphi_{I'}\bigl(\Delta - \hat\tau,\; R(\varphi_I(\hat\tau, x))\bigr).
  \label{eq:compose}
\end{equation}
The event time enters twice, since a later event lengthens the first flow and shortens the second.
For the exact flow, differentiating~\eqref{eq:compose} by the chain rule gives
\begin{align}
  D\Phi &= D\varphi_{I'}\bigl[\,D_xR\,(D\varphi_I + F_I^-\,D\hat\tau) - F_{I'}^+\,D\hat\tau\,\bigr] \nonumber\\
        &= D\varphi_{I'}\,\Xi\,D\varphi_I ,
  \label{eq:chain}
\end{align}
where the second line inserts $D\hat\tau$ and recovers~\eqref{eq:saltation}.
Ordinary automatic differentiation of~\eqref{eq:compose} therefore applies the saltation matrix without ever forming it.
The frozen-$\tau$ baseline replaces $\hat\tau$ with $\bar\tau$ and changes nothing else, which isolates the second term of~\eqref{eq:saltation}.
Because $\varphi$ in \eqref{eq:implicit} and \eqref{eq:compose} is the RK4 integrator itself, the result is the derivative of the simulated step, exact up to rounding for every step size $h$.

\begin{table}[t]
  \centering
  \caption{Contact Events, Their Jumps, and the Error of DiffTau}
  \label{tab:events}
  \setlength{\tabcolsep}{2.6pt}
  \begin{tabular}{llccc}
    \toprule
    Event & Guard $g$ & Jump at the event & Checked* & Error* \\
    \midrule
    Touchdown & gap & velocity and force & 881 & 1.2$\times$\tenneg{8} \\
    Slip-to-stick & sliding speed & force & 813 & 2.0$\times$\tenneg{8} \\
    Stick-to-slip & $\mu_s f_n - |f_t|$ & force if $\mu_s>\mu$ & 1158 & 1.2$\times$\tenneg{8} \\
    Lift-off & $f_n$ & none ($\Xi=\mathbf{1}$) & 656 & 1.1$\times$\tenneg{8} \\
    \bottomrule
        \multicolumn{5}{p{.94\columnwidth}}{\footnotesize *Number of events and median relative error of the derivative of $\tau$ along random directions in the policy parameters (Section~\ref{sec:exp-grad}).}
  \end{tabular}
\end{table}

Equation~\eqref{eq:chain} holds for every event with $\dot g_\ell \neq 0$, without any formula specific to the event type.
Contact mechanics determines at which events the second term of~\eqref{eq:saltation} matters.
Since $F$ stacks the velocity and the acceleration, the term is nonzero only if one of them jumps at the event (Table~\ref{tab:events}).
At touchdown, an impulse changes the velocity, and the contact force jumps from zero to a finite value.
At transitions between sticking and sliding, the velocity is continuous, but friction changes its nature.
On a sliding foot, it is prescribed by Coulomb's law as $\mu f_n$, whereas on a sticking foot, it is a constraint force that is only as large as needed~\cite{schutz2026koopman}.
When a foot stops sliding, friction therefore jumps at once to the force that holds it, even with equal coefficients.
When a foot starts to slide, friction drops from the static limit $\mu_s f_n$ to $\mu f_n$, so it jumps only if $\mu_s>\mu$.
At lift-off, the normal force has already decreased to zero and, with it, friction, which cannot exceed $\mu_s f_n$.
The dynamics are then continuous, and $\Xi=\mathbf{1}$~\cite{kong2024saltation}.
A new action also makes the force jump, but the control period fixes its time, so $D_x\tau=0$ and no correction arises.

The term also has a mechanical meaning, since it makes the derivative respect the constraint that the event activates.
After touchdown, the gap stays zero, and after slip-to-stick, the sliding velocity does.
In both cases, $D_xg\,F_{I'}^+=0$, and~\eqref{eq:saltation} gives $D_xg\,\Xi=0$.
To first order, a perturbed foot thus still ends on the ground or at rest, whereas frozen $\tau$ leaves it floating above the ground or sliding.
Slip-to-stick is easily overlooked, because the velocity shows no jump and soft-contact models usually let friction vary continuously with the sliding velocity.

\subsection{Replaying Events Backward}
\label{sec:method-replay}

The loop in Algorithm~1 runs until the slowest environment finishes, so its length depends on the data, and compiled frameworks such as JAX~\cite{bradbury2018jax} cannot differentiate such a loop in reverse.
Forward-mode differentiation remains possible but needs one pass per state and action dimension.

DiffTau separates the decisions from the arithmetic.
The forward pass records the decisions on a tape, namely whether each environment accepted the substep, processed an event, or waited in each iteration,
together with $\bar\tau$, the guard index, and the new mode of every event.
The backward pass replays the arithmetic with a fixed iteration count and reads all decisions from the tape.
It repeats neither the trial substeps that were discarded nor the root searches, and it inserts~\eqref{eq:implicit} at each recorded event.
All environments again share one computation path of fixed length, and a single reverse sweep returns
\begin{equation}
  \bigl(\lambda_k^{x},\, \lambda_k^{u}\bigr) = \bigl(D_x\Phi,\, D_u\Phi\bigr)^{\!\top} \bigl(e_z + \gamma\,\lambda_{k+1}\bigr),
  \label{eq:vjp}
\end{equation}
where $e_z$ selects the reward $r_k$ from $x_{k+1}$, and $\lambda_{k+1}$ is the gradient of the return from step $k+1$ on.

\subsection{Training the Actor}
\label{sec:method-rl}

The actor follows SHAC~\cite{xu2022shac} with its contact gradient replaced by~\eqref{eq:vjp}.
From an observation $o$, it outputs $u = \tanh\bigl(m_\theta(o) + \sigma_\theta\,\epsilon\bigr)$ with a learned mean $m_\theta$, noise $\epsilon \sim \mathcal{N}(0, \mathbf{1})$, and a state-independent $\sigma_\theta$.
Each update rolls out $N$ environments for $H$ control steps, sets $\lambda_H=\nabla_x V_{\psi'}(x_H)$, and applies~\eqref{eq:vjp} backward through the window with
\begin{align}
  \lambda_k &= \lambda_k^{x} + (D_x\pi_\theta)^{\top}\lambda_k^{u}, \nonumber\\
  \nabla_\theta J &= \frac{1}{NH}\sum_{i=1}^{N}\sum_{k=0}^{H-1} \gamma^{k} (D_\theta \pi_\theta)^{\top}\lambda_k^{u},
  \label{eq:actor}
\end{align}
where the environment index $i$ of $\lambda_k^u$ is omitted.
When an episode ends inside the window, a fall contributes zero value and a timeout is bootstrapped with the target critic.
The critic then regresses on TD($\lambda$) targets, in DiffTau together with gradient targets (Section~\ref{sec:method-critic}),
and its exponential moving average becomes the new target critic $V_{\psi'}$.

Impacts can amplify perturbations strongly, so a few samples may dominate the actor gradient.
Following~\cite{lu2026nablamimic}, we limit the norm of each sample's action adjoint $\lambda_k^{u}$ to $\rho$ times the batch median before it enters~\eqref{eq:actor}.
The actor and the critic are both trained with Adam, a linearly decaying learning rate, and clipping of the global gradient norm.
An actor step that would change the deterministic action $\tanh(m_\theta(o))$ on the states of the window by more than $\delta_{\max}$ in root mean square is shortened in proportion, and $\delta_{\max}$ decays with the learning rate.

\subsection{Supervising the State Gradient of the Critic}
\label{sec:method-critic}

\begin{figure}[t]
  \centering
  \includegraphics[width=\columnwidth]{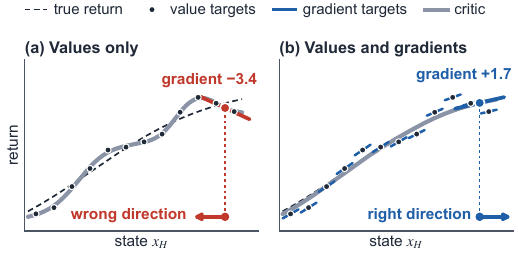}
  \caption{Why the critic is also fitted to gradients, in an illustrative one-dimensional example.
    Two copies of one network are fitted to the same twelve value targets, which carry errors of about 2\%.
    (a)~Fitted to values only, the critic is off by 1.1\% at the marked state, but its gradient there is $-3.4$ instead of $+1.9$, which would lead the actor toward lower return.
    (b)~Fitted also to exact gradients at the same twelve states, the critic has a gradient of $+1.7$ at the marked state.}
  \label{fig:critic}
\end{figure}

Beyond the window, the actor relies on the gradient of the target critic in~\eqref{eq:shac}.
The critic has a single output, the value, and its state gradient is obtained by differentiating the network.
Fitting the critic only to TD($\lambda$) values leaves this gradient unconstrained, so it can have the wrong sign even where the values are accurate (Fig.~\ref{fig:critic}).
The backward pass already computes what this gradient should approximate.
Apart from the clipping above, the adjoint in~\eqref{eq:actor} is
\begin{equation}
  \lambda_k = \frac{\partial}{\partial x_k}\Bigl[\sum_{j=k}^{H-1}\gamma^{j-k} r_j + \gamma^{H-k} V_{\psi'}(x_H)\Bigr],
  \label{eq:adjoint}
\end{equation}
the gradient of the current policy's return from $x_k$, with episode ends inside the window treated as above.
It includes the path through the policy and the dependence of every later event time on $x_k$.
DiffTau therefore fits the critic to values and gradients together,
\begin{equation}
  \begin{split}
  \mathcal{L}(\psi) ={}& \frac{\avgk\bigl[(V_\psi(x_k)-\hat V_k)^2\bigr]}{\sigma_V^2}\\
  &+ \beta\,\frac{\avgk\bigl[\|\nabla_x V_\psi(x_k)-\lambda_k\|^2\bigr]}{\avgk\bigl[\|\lambda_k\|^2\bigr]},
  \end{split}
  \label{eq:critic}
\end{equation}
where $\hat V_k$ are the TD($\lambda$) targets, $\avgk$ averages over the states of a minibatch, and $\sigma_V^2$ is the variance of $\hat V_k$ over the same minibatch.
The two normalizations make the weight $\beta$ independent of the reward scale.
Gradients are taken with respect to the normalized observation, and targets with a norm above three times the median are scaled down to that bound.
The targets require no extra simulation, and fitting them adds only a second differentiation of the critic.
With $\beta=0$, the critic reduces to that of SHAC up to the scale of the loss.

\section{Experiments}
\label{sec:exp}

The experiments answer four questions.
(Q1) Is the gradient of DiffTau exact, and how wrong does it become when only some event times are differentiated?
(Q2) Does DiffTau learn better policies than SHAC, PPO, and SAC?
(Q3) What do the exact gradients contribute to the actor and to the critic?
(Q4) What do they cost?

\begin{figure*}[t]
  \centering
  \includegraphics[width=\textwidth]{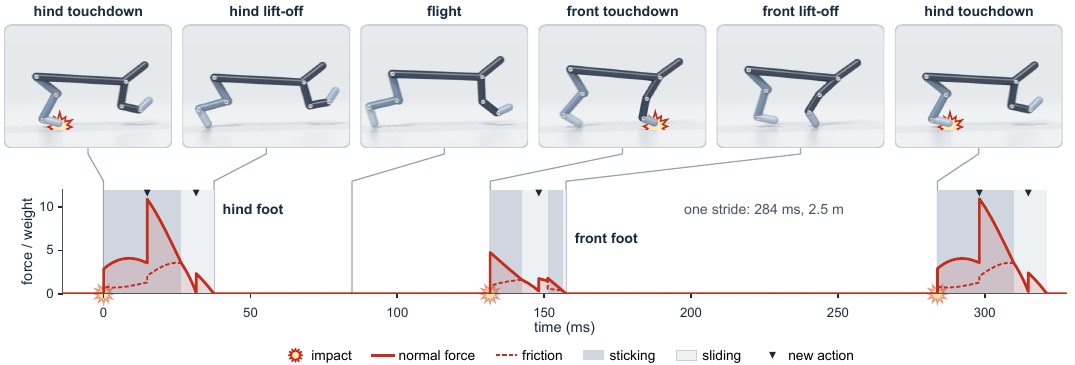}
    \caption{One stride of a trained DiffTau policy on HalfCheetah with deterministic actions.
    A line connects each image to its time in the plot of the contact force, summed over the two feet, which are never on the ground together.
    The stride contains two touchdowns, three stick-to-slip transitions, one slip-to-stick transition, and two lift-offs.
    Triangles mark new actions, at which the force also jumps although no contact event occurs.}
  \label{fig:stride}
\end{figure*}

\subsection{Setup}
\label{sec:exp-setup}

\textbf{Task.}
We train on the planar HalfCheetah of the SHAC benchmark~\cite{xu2022shac}, whose reward is the forward velocity minus 0.1 times the squared norm of the action.
Hard contact acts at nine points, namely both ends of each foot, one end of each thigh, both ends of the torso, and the head.
The friction coefficient is that of the benchmark, 1.0 for static and kinetic friction alike.
Episodes start from random perturbations of a nominal posture and last up to 1000 control steps at 60\,Hz, and training episodes of all methods also end when the torso pitches by more than 90\textdegree{}.

Fig.~\ref{fig:stride} shows how contact events occur in this task.
In one stride of 284\,ms, the feet touch the ground for only 22\% of the time but undergo eight events, which include all four types.
The normal force peaks at 11 times the body weight.

\textbf{Simulator.}
All methods are trained and evaluated in the hard-contact simulator of DiffTau, so that every learner sees the same physics.
The simulator is written in JAX~\cite{bradbury2018jax} and runs in double precision, with $K=16$ substeps of about 1\,ms per control step.
Away from contacts and joint limits, its accelerations agree with those of MuJoCo~\cite{todorov2012mujoco} for the same model to a relative error below \tenneg{14}.

\textbf{Baselines.}
SHAC~\cite{xu2022shac} was introduced with a soft-contact simulator.
Our implementation runs in the simulator of DiffTau with frozen $\tau$ and fits the critic to values alone.
Like the derivative of a time-stepping simulator, its gradient thus misses how event times vary.
PPO~\cite{schulman2017ppo} and SAC~\cite{haarnoja2018sac} use only rewards and need no gradient through the simulator.
SAC tunes its temperature automatically~\cite{haarnoja2018sacapps}.

\textbf{Tuning and evaluation.}
Each method is tuned by Bayesian optimization with the tree-structured Parzen estimator of Optuna~\cite{akiba2019optuna} for the return of its final policy after $10^6$ samples, where a sample is one control step of one environment.
A study, warm-started from earlier ones, evaluates 64 configurations on two seeds each and selects among the best four by their mean return on eight new seeds.
PPO uses 32 and SAC 8 parallel environments, chosen in a preliminary comparison.
DiffTau and SHAC each receive one study with 4 environments and one with 8, and use 8 unless 4 raise the mean return by more than 1\%.

The selected configuration of each method (see the appendix) is then trained on 16 new seeds.
We report the return of the final policy over 100 fixed initial states with deterministic actions,
aggregated over the seeds as the interquartile mean (IQM) with a 95\% bootstrap confidence interval~\cite{agarwal2021precipice}.
Differences between methods are differences of IQMs, with intervals from resampling the seeds in pairs.

\subsection{Gradients Through Hard-Contact Events (Q1)}
\label{sec:exp-grad}

\begin{figure*}[t]
  \centering
  \includegraphics[width=\textwidth]{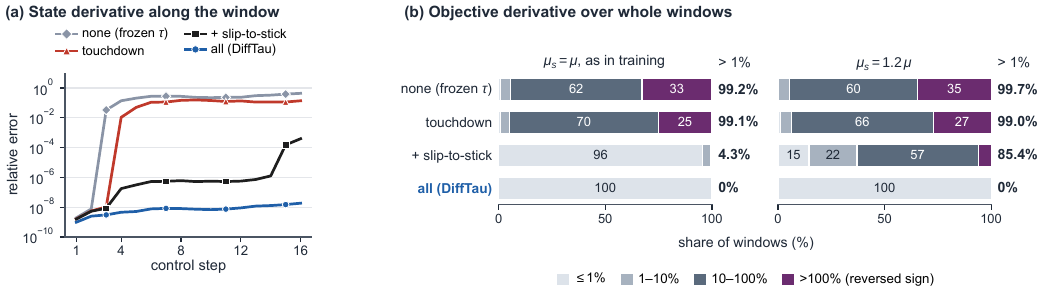}
  \caption{Gradient error when none, some, or all event times are differentiated.
    (a)~Relative error of the state derivative along the window on HalfCheetah, as the median over the 347 of 512 environments whose event sequence the perturbation leaves unchanged.
    (b)~Whole windows, grouped by the relative error of the directional derivative of the training objective.
    The numbers beside the bars give the share above 1\%.
    The panels cover 1024 and 1023 windows from eight policies.
    In the right panel, the same policies run with a larger static coefficient, without retraining.}
  \label{fig:graderr}
\end{figure*}

We compare derivatives along random directions in the policy parameters with central finite differences in double precision, at eight of the 16 final policies evaluated below.
Errors of scalar derivatives are relative to the larger magnitude of the pair, and those of state derivatives to the norm of the reference.
Besides DiffTau, we evaluate three variants that differentiate fewer event times:
none (frozen $\tau$, as in SHAC), touchdown, and touchdown with slip-to-stick.

\textbf{Every event type.}
Table~\ref{tab:events} covers 3508 events of the HalfCheetah policies.
DiffTau matches the finite-difference derivative of the event time with a median error of at most 2.0$\times$\tenneg{8} for each of the four event types.
Fig.~\ref{fig:graderr}(a) follows the state derivative along the window.
After 16 control steps, frozen $\tau$ leaves a median error of 44\%, and differentiating touchdown alone still leaves 14\%.
Adding slip-to-stick, the other event at which the force jumps for $\mu_s=\mu$, lowers it to 0.04\%.
The times of lift-off and stick-to-slip account for the rest.
The force is continuous at these events, so their times do not matter in the exact flow and enter only through the error of the numerical integration.
With $\mu_s=1.2\,\mu$, the force also jumps at stick-to-slip, and omitting these two times raises the error to 1.2\%, against 2.1$\times$\tenneg{8} with DiffTau.
In this setting, the event-time derivatives of DiffTau have a median error of at most 1.9$\times$\tenneg{8} for each event type over 3520 events.

\textbf{Whole windows.}
Fig.~\ref{fig:graderr}(b) groups whole windows by the error in the directional derivative of the training objective~\eqref{eq:shac}.
A window spans 16 control steps, as in training.
A finite difference serves as reference if its values at two neighboring perturbation sizes agree to within 0.1\%.
Under our error measure, an error above 100\% means that the derivative has the wrong sign, and vice versa.
With frozen $\tau$, the error exceeds 1\% in 99\% of the windows, and the sign is wrong in 33\%.
Differentiating touchdown alone still leaves 99\% of the windows above 1\% and 25\% with the wrong sign.
Adding slip-to-stick lowers the share above 1\% to 4.3\%.
As contact mechanics predicts, the time of stick-to-slip matters as well once static friction exceeds kinetic friction.
With $\mu_s=1.2\,\mu$, touchdown and slip-to-stick together leave 85\% of the windows above 1\%.
DiffTau exceeds 1\% in no window in either setting, with median errors of at most 5.8$\times$\tenneg{8}.

\subsection{Comparison With SHAC, PPO, and SAC (Q2)}
\label{sec:exp-main}

\begin{figure*}[t]
  \centering
  \includegraphics[width=\textwidth]{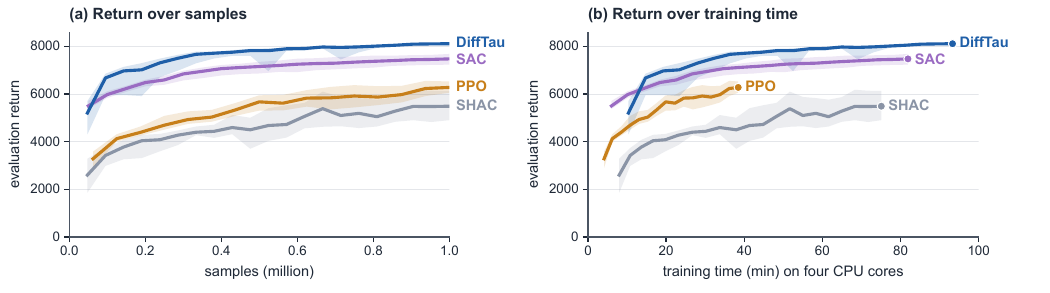}
  \caption{Learning curves on HalfCheetah (a)~over samples and (b)~over training time, which is the mean of three timed runs.
    Lines show the IQM over 16 seeds of the return from 20 fixed initial states, and bands its 95\% bootstrap confidence interval.
    Every method stops after one million samples.}
  \label{fig:curves}
\end{figure*}

\begin{table}[t]
  \caption{Return and Sample Efficiency on HalfCheetah (IQM Over 16 Seeds)}
  \label{tab:main}
  \centering
  \setlength{\tabcolsep}{4pt}
    \begin{tabular}{lcccc}
    \toprule
    & & Training & \multicolumn{2}{c}{Samples to*} \\
    & Final return [95\% CI] & average & PPO & SAC \\
    \midrule
        \multicolumn{5}{l}{\textit{Each method tuned separately}} \\
    PPO & 6283 [6053, 6547] & 5121 & 1000k & -- \\
    SAC & 7478 [7237, 7688] & 6758 & 159k & 1000k \\
    SHAC & 5504 [4906, 6135] & 4330 & -- & -- \\
    DiffTau & \textbf{8114} [8093, 8118] & \textbf{7295} & \textbf{82k} & \textbf{279k} \\
    \midrule
    \multicolumn{5}{l}{\textit{Event times differentiated, critic fitted to values only}} \\
    None (frozen $\tau$) & 5584 [5235, 5973] & 4578 & -- & -- \\
    Touchdown & 7256 [5986, 7730] & 5440 & 510k & -- \\
    All events & 7939 [6402, 8025] & 6340 & 342k & 681k \\
    \midrule
    \multicolumn{5}{l}{\textit{Event times differentiated, critic also fitted to gradients}} \\
    None (frozen $\tau$) & 5902 [5556, 6283] & 4773 & -- & -- \\
    Touchdown & 7852 [7735, 7935] & 6774 & 189k & 507k \\
    All events (DiffTau) & 8114 [8093, 8118] & 7295 & 82k & 279k \\
    \bottomrule
    \multicolumn{5}{p{.96\columnwidth}}{\footnotesize Training average is the mean return over the one million samples, taken as zero before training. *Samples until the learning curve reaches the end of that of PPO or SAC in Fig.~\ref{fig:curves}(a), or -- if it does not.}
  \end{tabular}
\end{table}

Fig.~\ref{fig:curves}(a) and Table~\ref{tab:main} compare the four methods.
DiffTau attains the highest final return, 8114, against 7478 for SAC, 6283 for PPO, and 5504 for SHAC.
These are gains of 636 [425, 877] over SAC, 1831 [1565, 2056] over PPO, and 2610 [1960, 3202] over SHAC,
which shares the learner of DiffTau but neither its contact gradient nor its critic targets.
With frozen $\tau$, the first-order learner thus ends below PPO, whereas with exact gradients for both actor and critic it ends above SAC.
DiffTau also learns faster.
Its return averaged over training is 8\% above that of SAC.
It reaches the final return of PPO after about 82{,}000 samples, 12 [7.5, 14.3] times fewer than PPO itself, and that of SAC after about 279{,}000, 3.6 [2.6, 4.6] times fewer.

\subsection{Ablations (Q3)}
\label{sec:exp-ablation}

\begin{figure*}[t]
  \centering
  \includegraphics[width=\textwidth]{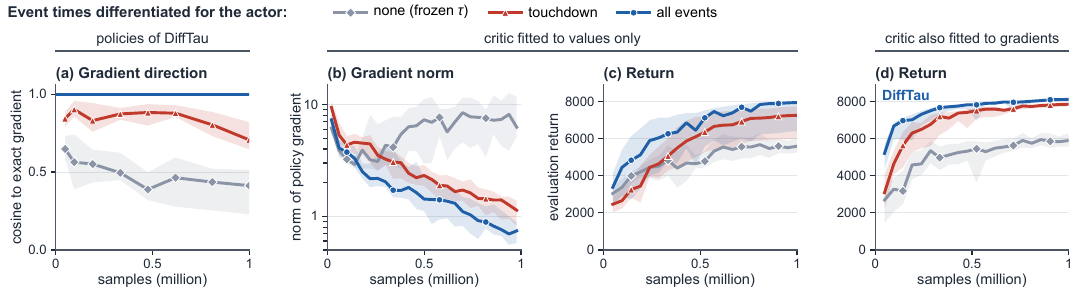}
    \caption{Ablation of DiffTau on HalfCheetah over 16 seeds.
    All panels compare the same three choices of event times differentiated for the actor.
    (a)~Cosine between the batch gradient and the exact one on the same samples, both with action adjoints clipped as in training, for policies of DiffTau at eight stages of training. With all events, it is one by definition.
    (b)~Norm of the policy gradient before global clipping and (c)~return, with the critic fitted to values only.
    (d)~Return with the critic also fitted to the gradients from the backward pass of the same variant.
    Lines in (a) and (b) show medians over the seeds, and bands the quartiles. Returns are as in Fig.~\ref{fig:curves}.}
  \label{fig:ablation}
\end{figure*}

\begin{figure}[t]
  \centering
  \includegraphics[width=\columnwidth]{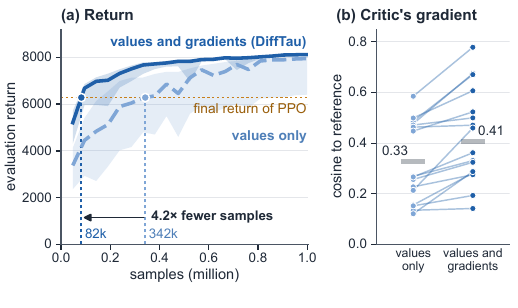}
  \caption{Effect of the critic's gradient targets on HalfCheetah.
    (a)~Return when the actor differentiates every event time in both cases. Lines and bands are as in Fig.~\ref{fig:curves}.
    (b)~Cosine between the state gradient of the critic and a reference, the gradient of the discounted return over 96 control steps, bootstrapped with the target critic of the fixed policy and averaged over 16 draws of the exploration noise. The policy is fixed after 190{,}000 samples, and each critic is trained for 1000 updates. Each line shows one seed as the median over up to 32 states, averaged over two policies, one from each variant in~(a). Bars show the IQM.}
  \label{fig:effect}
\end{figure}

The lower part of Table~\ref{tab:main} varies the event times differentiated for the actor (Fig.~\ref{fig:ablation}) and the targets of the critic (Fig.~\ref{fig:effect}).
All variants keep the configuration of DiffTau, whereas SHAC in the upper part has its own.

\textbf{Actor.}
Differentiating more event times yields a higher return.
We compare backward passes that differentiate no event time (as in SHAC), only the time of touchdown, or the times of all events.
With the critic also fitted to the gradients of each variant's own backward pass, the final return is 5902 with frozen $\tau$, 7852 with touchdown alone, and 8114 with all events (Fig.~\ref{fig:ablation}(d)).
Differentiating every event time thus adds 2212 [1823, 2556] over frozen $\tau$ and 262 [173, 379] over touchdown alone, with a higher return for 14 of the 16 seeds in the latter comparison.
With a critic fitted to values alone, the two gains are 2354 [627, 2735] and 682 [$-$938, 1906] (Fig.~\ref{fig:ablation}(c)).
Since the two friction coefficients are equal in training, slip-to-stick is the only other event at which the force jumps, and its time accounts for almost all of the gradient error that remains with touchdown alone (Fig.~\ref{fig:graderr}(b)).
With more accurate gradients for both actor and critic, DiffTau reaches the final return of SAC with 1.8 [1.3, 2.5] times fewer samples than its variant that differentiates touchdown alone.

Averaging over a batch reduces the error of single windows but does not restore the direction of the gradient.
Fig.~\ref{fig:ablation}(a) compares the batch gradients on the policies of DiffTau, where all variants see the same samples.
The reference gradient differentiates every event time and, without clipping, agrees with finite differences to within 1\% in all 3072 windows tested at three stages of training.
The median cosine to this reference stays between 0.71 and 0.90 with touchdown alone, whereas it falls from 0.65 to 0.41 with frozen $\tau$.
At the end of training, the cosine is negative for 1\% of the batch gradients with touchdown alone and for 21\% with frozen $\tau$.
The returns follow the same order.
As the policy approaches its final return, the gradient norm falls about tenfold with all events and eightfold with touchdown alone, but not at all with frozen $\tau$ (Fig.~\ref{fig:ablation}(b)).

\textbf{Critic.}
Supervising the critic with the exact gradients of the backward pass makes learning faster and more consistent.
Fig.~\ref{fig:effect}(a) compares DiffTau with the variant whose critic is fitted to values only, while the actor differentiates every event time in both.
The gradient targets reduce the samples needed to reach the final return of PPO from 342{,}000 to 82{,}000, by a factor of 4.2 [1.6, 10.6], and those needed to reach that of SAC from 681{,}000 to 279{,}000.
After 200{,}000 samples, the return is 7049 instead of 5196, a difference of 1853 [204, 3568].
The final return is higher by 175 [88, 1701], and its confidence interval narrows from [6402, 8025] to [8093, 8118].
The targets also make the state gradient of the critic more accurate.
In Fig.~\ref{fig:effect}(b), two critics are trained from the same initial weights on the same rollouts of a fixed policy and differ only in the gradient targets.
The cosine between the state gradient of the critic and a reference computed from longer rollouts rises from 0.33 to 0.41, by 0.08 [0.05, 0.15], and it does so for all 16 seeds.
Averaged over training, the targets raise the return by 955 [442, 2235] with all events and by 1334 [508, 2120] with touchdown alone, but only by 194 [$-$463, 787] with frozen $\tau$, where they carry the same error as the policy gradient.

\subsection{Computational Cost (Q4)}
\label{sec:exp-cost}

We time all methods on the same machine with two AMD EPYC 9455 processors, using four CPU cores per run.
Times are averages over three seeds and include compilation but not evaluation.
One million samples on HalfCheetah take 93.3\,min with DiffTau, 75.1\,min with SHAC, 81.9\,min with SAC, and 38.5\,min with PPO (Fig.~\ref{fig:curves}(b)).
The backward pass accounts for 49\% of the time of DiffTau and the forward simulation for 41\%.
Since DiffTau needs fewer samples, it reaches the final return of PPO in 13.5\,min, 35\% of a full PPO run,
and that of SAC in 31.7\,min, 39\% of a full SAC run.
It uses only 8 parallel environments, so a few CPU cores suffice.

\section{Conclusion}
\label{sec:conclusion}

We presented DiffTau, which differentiates through every hard-contact event of a legged robot, including the time at which it occurs.
Events are located to within \tenneg{14}\,s in every environment of a batch, and one backward pass through their exact saltation matrices trains both the actor and the critic.
The resulting gradients agree with finite differences, whereas with frozen $\tau$ the directional derivative has the wrong sign in about a third of the windows.
Contact mechanics yields a simple rule.
The time of an event must be differentiated whenever the velocity or the contact force jumps there.
On HalfCheetah, the same first-order learner with frozen $\tau$ does not reach the final return of PPO, whereas with exact gradients for both actor and critic it exceeds that of SAC, so the accuracy of the contact gradient decides whether first-order learning pays off.
Both parts of the method contribute.
Differentiating every event time, not only that of touchdown, raises the final return, and supervising the critic with the same gradients makes learning faster and more consistent.

DiffTau differentiates the events that occur along a trajectory and gives no direction toward events that do not occur, which relaxed gradients can provide~\cite{kim2026diffcontact}.
Future work will extend DiffTau, evaluated here in simulation on a planar robot with point contacts, to three-dimensional robots such as the quadruped Ant, to humanoid robots with patch contacts, and to hardware.

\section*{Appendix: Hyperparameters and Sensitivity}

\begin{table*}[t]
  \caption{Selected Hyperparameters and Search Ranges on HalfCheetah}
  \label{tab:hyper}
  \centering
  \setlength{\tabcolsep}{5pt}
  \begin{tabular}{lccccccc}
    \toprule
    & DiffTau & SHAC & Range & PPO & Range & SAC & Range \\
    \midrule
    Parallel environments & 8 & 8 & 4, 8 & 32 & -- & 8 & -- \\
    Window $H$ / rollout length & 16 & 16 & -- & 32 & -- & -- & -- \\
    Learning rate, actor*\textdagger{} ($\times$\tenneg{4}) & 5.9 & 7.2 & 5--100 & 1.6 & 1--30 & 9.4 & 1--10 \\
    Learning rate, critic* ($\times$\tenneg{4}) & 4.1 & 5.4 & 1--30 & -- & -- & -- & -- \\
    Discount $\gamma$ & 0.981 & 0.994 & 0.98--0.998 & 0.981 & 0.95--0.995 & 0.985 & 0.95--0.995 \\
    Trace parameter $\lambda$ & 0.965 & 0.914 & 0.9--0.99 & 0.959 & 0.8--0.98 & -- & -- \\
    Target smoothing & 0.914 & 0.917 & 0.9--0.999 & -- & -- & 0.990 & 0.98--0.999* \\
    Initial log std.\ of the policy & $-$2.95 & $-$2.03 & $-$4 to 0 & $-$0.37 & $-$1.5 to 0.5 & -- & -- \\
    Gradient-norm bound, actor*\textdagger{} & 7.6 & 8.9 & 0.3--10 & 3.9 & 0.2--5 & -- & -- \\
    Clipping ratio $\rho$ & 10 & 10 & off, 1.5--30 & -- & -- & -- & -- \\
    Step bound $\delta_{\max}$* & 0.079 & 0.145 & 0.005--0.3 & -- & -- & -- & -- \\
    Epochs per update\textdaggerdbl{} & 8 & 8 & 4, 8, 16 & 5 & -- & -- & -- \\
    Critic gradient weight $\beta$* & 0.69 & -- & 0.01--3 & -- & -- & -- & -- \\
    KL divergence* / clip range & -- & -- & -- & 0.039 / 0.21 & 0.004--0.06 / 0.1--0.3 & -- & -- \\
    Value-loss weight* & -- & -- & -- & 1.12 & 1--8 & -- & -- \\
    Reward scale* / initial temperature* & -- & -- & -- & -- & -- & 0.67 / 0.034 & 0.1--10 / 0.01--1 \\
    Target entropy ($\times$ default) & -- & -- & -- & -- & -- & 1.19 & 0.25--2 \\
    \bottomrule
    \multicolumn{8}{l}{\footnotesize *Searched on a logarithmic scale. \textdagger{}For PPO and SAC, of all networks. \textdaggerdbl{}Of the critic for DiffTau and SHAC, of both networks for PPO.}
  \end{tabular}
\end{table*}

Table~\ref{tab:hyper} lists the selected hyperparameters and their search ranges.
DiffTau and SHAC share the same ranges.
The actor and the critic of DiffTau and SHAC are separate networks with hidden layers of 400, 200, and 100 ELU units and layer normalization.
The actor and the critic of PPO share hidden layers of the same sizes without layer normalization, whereas SAC uses two layers of 256 ReLU units for its actor and each of its two critics.
All methods normalize observations by running statistics and are trained with Adam, with moment coefficients of 0.7 and 0.95 in DiffTau and SHAC and of 0.9 and 0.999 in PPO and SAC.
DiffTau and SHAC decay their learning rates linearly to \tenneg{5}, bound the gradient norm of the critic by 1.0, and, like PPO, split each epoch into four minibatches.
PPO adapts its learning rate to the KL divergence and uses $\gamma=0.99$ in the bootstrap at time limits.
SAC keeps its learning rate constant, starts with 10{,}000 random actions, and performs one update per sample with batches of 256 from a buffer that holds all samples.

\begin{figure}[t]
  \centering
  \includegraphics[width=\columnwidth]{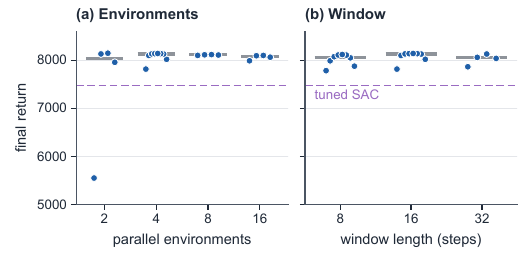}
    \caption{Final return of one DiffTau configuration on HalfCheetah for (a)~different numbers of parallel environments, with a window of 16 control steps, and (b)~different window lengths, with 4 environments.
    Dots show single seeds, four or eight per setting, and bars their median.
    The dashed line marks the IQM of tuned SAC.}
  \label{fig:sensitivity}
\end{figure}

Fig.~\ref{fig:sensitivity} varies the number of environments and the window length for one configuration from the study with 4 environments, without retuning.
The configuration itself and the window of 8 steps have eight seeds each, and the other settings have four.
The median final return hardly changes and stays between 8047 and 8133 for 2 to 16 environments and for windows of 8 to 32 control steps.

\end{document}